\documentclass[10pt,twocolumn,letterpaper]{article}

\usepackage[pagenumbers]{cvpr}  

\usepackage{cuted} 

\usepackage{currfile} 

\usepackage{caption} 

\usepackage{booktabs}   
\usepackage{multirow}   
\usepackage{amssymb}    
\usepackage{bm}
\usepackage{makecell}   
\usepackage{graphicx}
\usepackage{dblfloatfix}

\definecolor{cvprblue}{rgb}{0.21,0.49,0.74}
\usepackage[pagebackref,breaklinks,colorlinks,allcolors=cvprblue]{hyperref}

\def\confName{CVPR}
\def\confYear{2027}

\newcommand{\method}{EgoWAVE}

\newcommand{\stT}{\mathsf{T}}
\newcommand{\stP}{\mathsf{P}}
\newcommand{\stR}{\mathsf{R}}
\newcommand{\stS}{\mathsf{S}}
\newcommand{\Tr}{\textsc{Transition}}
\newcommand{\Pu}{\textsc{Pursuit}}
\newcommand{\Rf}{\textsc{Refixation}}
\newcommand{\St}{\textsc{Stable}}

\newcommand{\ind}{\mathbf{1}}

\def\arxivbuild{}

\title{EgoWAVE: Eye and Head Motion Decide When and Where to Encode\\
       for Efficient Egocentric Video Understanding on AR Glasses}

\author{Shubham Ojha \qquad Satyapragnya Kar$^{*}$ \qquad Julia Gontijo Lopes$^{*}$\\
Xintong He \qquad Sai Qian Zhang\\[4pt]
New York University\\
{\tt\small so2754@nyu.edu}
}

\begin{document}
\maketitle
{\renewcommand{\thefootnote}{\fnsymbol{footnote}}\footnotetext[1]{Equal contribution.}}
\begin{abstract}
AR glasses are emerging as always-on personal assistants that see the world from their wearer's
eyes and answer questions about everyday life. Answering such questions requires a vision-language model
(VLM) to reason over long egocentric videos, but encoding every frame at full resolution causes an
explosion of visual tokens in both time and space, at a cost far beyond the memory, latency and
power budget of an always-on headset. Most existing methods compress visual tokens only after the
vision encoder has processed every frame. As a result, an always-on AR headset still pays the full cost of
encoding its video stream, a cost that resource-constrained devices cannot afford. To address this, we draw
two inspirations from the human visual system. First, because the camera is
head-mounted, what the wearer sees changes only when the head or eyes move. Second, human vision
is foveated: acuity peaks at the gaze point and fades toward the periphery. Building on these observations, we present \method{}
(Egocentric When-And-Where Visual Encoding), a framework that compresses visual input before the
vision encoder using signals the headset already measures, such as head motion from its IMU and
gaze from its eye tracker. For temporal compression, a tiny network reads head motion, eye
motion and the agreement between their directions to decide \emph{when} a frame is worth encoding,
without ever looking at its pixels; it is trained by self-supervised cross-modal distillation from
a frozen vision foundation model. For spatial compression, we foveate the tokens of each
encoded frame: the region around the gaze keeps full resolution, and resolution decreases
progressively toward the periphery.
Across four VLMs on EgoEverything and HD-EPIC Kitchens, \method{} stays within 0.6 points of
uniform sampling's average accuracy at 10\% of its visual tokens, while cutting compute by 6--10$\times$, time to
first token by 1.9--5.6$\times$ and energy by 73--84\% on edge devices (Jetson Orin and Magic Leap~2).
\end{abstract}

\section{Introduction}
\label{sec:intro}

Augmented reality (AR) is emerging as a promising platform for intelligent computing, integrating sensing, perception, memory, and speech to enable context-aware assistance across healthcare~\cite{gerup2020augmented, chengoden2023metaverse}, education~\cite{westin2022inclusive, al2023analyzing}, industry~\cite{chidsin2021ar}, and everyday activities~\cite{cai2025aiget,kim2025go}. In particular, AR glasses are evolving into always-on personal assistants that continuously observe the environment from the wearer's perspective. By combining egocentric perception with persistent memory and reasoning capabilities, these devices can function as embodied AI agents that understand ongoing activities, retain relevant experiences, and answer questions about the wearer's surroundings~\cite{engel2023aria,tang2026egoeverything}. Many of the
most useful questions concern the past: ``Where did I leave the blue kettle?'', ``Did I turn off
the stove?'', or ``How many plates were in the drawer?''. Answering them requires a
vision-language model (VLM) to reason over a long first-person video, often minutes or hours of
it~\cite{9879279,mangalam2023egoschema,tang2026egoeverything}. Because answers are
needed at any moment, the assistant should process the video on the device itself rather than
stream every frame to the cloud, which adds latency.

Long-video processing is computationally expensive for VLMs, particularly on resource-constrained AR devices. Each frame generates numerous visual tokens, resulting in tens of thousands of tokens for long videos. This introduces two major costs: the vision encoder must continuously process incoming frames, while the language decoder must process the resulting tokens during prefill and maintain their key-value (KV) cache. On AR glasses with limited memory, mobile-class processors, and tight battery budgets, these operations incur substantial computational, memory, and energy overhead, leading to high response latency. Naively reducing the frame rate or resolution lowers these costs, but risks discarding visual details and events needed to answer user queries.

A large body of work makes video VLMs efficient by removing redundant visual tokens. Frame
selection keeps the frames most different from their
neighbors~\cite{shen2025longvu}, and token pruning and merging methods drop or merge tokens that
repeat over time or within a frame~\cite{tao2025dycoke,shen2025fastvid,huang2025prunevid,
10.1145/3746027.3754839,chen2026streamingtom}. These methods share two limitations on a headset. First,
they act \emph{after} the vision encoder: every frame is still captured and encoded at full
resolution, and only the decoder's cost is reduced. Second, their decisions rely on the pixels or
on visual features, so deciding what to drop itself costs computation. A head-mounted device,
however, has access to signals that no camera-only method uses: the wearer's own eye and head
motion. This calls for taking inspiration from the human visual system, which compresses visual
input both in time and in space.

An AR headset records the scene with an outward-facing camera, the eyeballs with inward-facing
eye-tracking cameras, and head movement with an IMU~\cite{engel2023aria}. The scene changes only
when the head or eyes move~\cite{land2001eye}, and their combination tells how. When both shift,
the wearer turns to a new part of the scene (\Tr{}). When the head moves while the eyes stay on a
target, the view changes but the attended content does not (\Pu{}). When the eyes jump while the
head is still, the attended content changes but the view does not (\Rf{}). When both are still,
frames are nearly identical (\St{}). Human vision is also foveated: we see fine detail only around
the gaze, and the periphery gives only a coarse gist~\cite{rosenholtz2016capabilities,
jabbireddy2022foveated}. The headset therefore knows, before processing any pixel, \emph{when} a
frame brings something new and \emph{where} in it detail matters.

Building on this insight, we present \method{} (Egocentric When-And-Where Visual Encoding), a
plug-in for existing VLMs that requires no VLM fine-tuning. Its temporal module is a tiny network
that reads eye and head motion and decides
which moments are worth encoding. It is trained by self-supervised cross-modal distillation. Its spatial module tokenizes each
selected frame non-uniformly, with full-resolution tokens near the gaze and progressively coarser
tokens toward the periphery, inside the VLM's own frozen vision encoder. Because both decisions are made
before the vision encoder runs, \method{} reduces the cost of the encoder as well as the
decoder, whereas methods acting after the encoder save only on the decoder.

Our contributions are:
\begin{itemize}
  \item We show that whether an egocentric frame brings new content can be predicted without
        looking at the image, from eye and head motion alone, and we learn this predictor by
        self-supervised cross-modal distillation from a frozen vision foundation model.
  \item We introduce \method{}, which compresses egocentric video in time and in space
        \emph{before} the vision encoder, using only signals the headset already measures and
        without modifying or fine-tuning the VLM, whereas existing methods compress after it.
  \item Across four VLMs and two egocentric benchmarks, \method{} stays within 0.6 points of
        uniform sampling's accuracy at 10\% of its budget, while cutting compute by 6--10$\times$,
        time to first token by 1.9--5.6$\times$ and energy by 73--84\% on edge devices.
\end{itemize}

\section{Background and Related Work}
\label{sec:related}

\subsection{Human Eye and Head Behavior}
\label{sec:bg-eye}

\paragraph{Eye movements.}
Human gaze moves through three kinds of eye movement~\cite{kowler2011eye,leigh2015neurology}.
Most of the time the eyes \emph{fixate}: they rest on one target for a few hundred milliseconds,
and this is when visual information is taken in~\cite{rayner1998eye}. Between fixations,
\emph{saccades} move the gaze to the next target about three times per
second~\cite{rayner1998eye}. Each saccade is a rapid jump that lasts only tens of milliseconds and
can exceed several hundred degrees per second~\cite{robinson1964mechanics,bahill1975main}. Because
visual sensitivity is strongly suppressed during a
saccade~\cite{matin1974saccadic,idrees2020perceptual}, the frames seen while it is under way are
largely not perceived. Finally, when the target itself moves, the eyes follow it with
\emph{smooth pursuit}, keeping it on the fovea~\cite{lisberger1987visual}.

\paragraph{Head motion and eye-head coordination.}
Where a person looks in the world depends on both the head and the eyes, which work together in
the following ways. Large gaze shifts combine a saccade with a head
turn~\cite{guitton1987gaze,freedman2008coordination}. Otherwise, the vestibulo-ocular reflex
counter-rotates the eyes within about 10\,ms to keep the gaze on a target as the head
moves~\cite{angelaki2008vestibular}.

\paragraph{Head motion from IMUs in egocentric vision.}
Head-worn devices measure head motion with inertial measurement units (IMUs), which are cheap,
always on and far less costly to process than camera frames. IMU signals have been used with
egocentric video to estimate device motion in real time~\cite{li2026mario}, to align motion with
video~\cite{moon2023imuclip}, and, closest to our work, to distill a heavy video model into a
lightweight IMU-based student for action recognition~\cite{tan2023egodistill,chowdhury2025egoadaptadaptivemultisensorydistillation}.
These methods use head motion to replace or complement visual features for recognition.
\method{} instead distills a frozen vision foundation model into a network that reads eye
\emph{and} head motion together, and uses it to decide which frames a frozen VLM encodes, before
any pixel is processed.

\subsection{Efficient Video VLMs}
\label{sec:bg-efficient}
A rapidly growing line of work reduces the visual tokens that video VLMs process. Spatial
methods merge or prune tokens within a frame based on their similarity or on attention
scores~\cite{bolya2023token,11092998,Chen2024AnII}, or pool the token grid of every
frame to a coarser resolution. Temporal methods remove redundancy across frames: DTD drops
tokens that are similar to those of the previous frame~\cite{10.1145/3746027.3754839}, and LongVU drops
frames that are similar to their neighbors in DINOv2 feature space~\cite{shen2025longvu}.
Spatiotemporal methods combine both: DyCoke merges tokens that repeat across a short window of
frames~\cite{tao2025dycoke}, PruneVid merges static tokens over time and clusters similar
tokens within a frame~\cite{huang2025prunevid}, FastVID segments the video into scenes and
prunes tokens by density within each segment~\cite{shen2025fastvid}, and StreamingTOM
compresses the tokens of each incoming frame against the previous one for streaming
input~\cite{chen2026streamingtom}. Gaze-driven methods instead keep the tokens around the
user's point of regard, cropping the attended region of each frame~\cite{chen2025gazevlm}.
However, all of these methods decide what to keep from the visual tokens themselves, so every
frame must first be captured and passed through the vision encoder at full resolution: they
reduce the cost of the language decoder, but the vision encoder still processes the entire
video. AutoGaze~\cite{man2025la3d} moves the decision before the vision encoder, but it does
so with a learned model that reads the pixels of every frame, and it requires adapting the
encoder to multi-scale patches. In contrast, \method{} decides \emph{when} and \emph{where} to
encode before the vision encoder runs, from eye and head motion that the headset already
measures, without reading a single pixel and without modifying or fine-tuning the VLM. Its
decisions are therefore nearly free, and it reduces the cost of both the vision encoder and the
language decoder.

\subsection{Foveation for Vision Models}
\label{sec:bg-fovea}

\paragraph{Gaze-driven perception in AR.}
Closest to our setting, FovealSeg~\cite{11093108} makes instance segmentation
affordable on AR devices by segmenting only the gazed object, skipping saccades and reusing results
while the gaze stays on it. SOLO~\cite{xia2026solo} extends this with hardware--algorithm co-design. Both target
segmentation of the gazed object, whereas VLM question answering is more challenging: it also needs
information from the gaze's surroundings, not only from the gaze location itself.

\paragraph{Foveated encoding.}
Several methods build foveation into the vision model itself, either in how it tokenizes the
image or in how it samples pixels. On the tokenization side, Segment This
Thing~\cite{Schmidt_2025_CVPR} uses patches that grow with distance from a point prompt, segmenting the
prompted object from far fewer tokens than uniform patching, and FAVE~\cite{mukherjee2026favefoveatedadaptivevisual} encodes
externally selected regions at high acuity with a lightweight variable-resolution ViT, adding one
token per region to a frozen VLM. On the sampling side, FOVI~\cite{blauch2026fovi} maps a
retina-like, variable-resolution sensor onto a uniformly dense, cortex-like grid on which standard
networks such as an adapted DINOv3 operate, and LLMind~\cite{debnath2026llmind} allocates pixels
following cortical magnification without training, refining the allocation through closed-loop
feedback from the VLM. Unlike these methods, which foveate single images and mostly train or adapt
the vision model, \method{} foveates every frame of a video stream around the measured gaze,
inside a frozen VLM encoder with no training.

\begin{figure}[t]
  \centering
  \includegraphics[width=\linewidth]{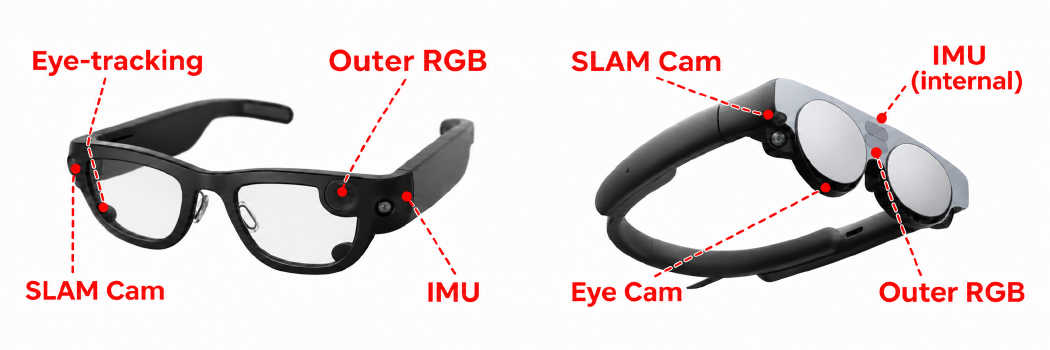}
  \caption{\textbf{AR headsets with eye tracking.} Left: Meta Aria glasses~\cite{engel2023aria},
    which record our data: an outward-facing RGB camera, inward-facing eye-tracking cameras and
    IMUs. Right: Magic Leap~2~\cite{magicleap2}, a commercial AR headset with the same sensors.}
  \label{fig:aria}
\end{figure}

\section{Methodology}
\label{sec:method}


Consider an egocentric video stream $\mathcal{V}=\{I_t\}_{t=0}^{N-1}$ captured by the
outward-facing camera of an AR headset, where $I_t$ is the RGB frame at time step $t$ and $N$ is
the number of frames captured before the user asks a text question $q$ about the video. The vision encoder $E$ runs continuously: as the video streams in, a video VLM samples
$K\le N$ frames, usually uniformly in time, and encodes each one as it arrives. $E$ resizes each frame to a fixed resolution and splits it into $p\times p$ patches; after its
transformer layers, a merger fuses every $m\times m$ block of patch tokens into one visual token.
Each visual token thus covers a $c\times c$ pixel region, which we call a \emph{token cell}, with
$c=mp$. The token cells tile the frame in an $H\times W$ grid, giving $HW$ tokens per frame, which
are passed to the language decoder when $q$ arrives.
The cost of the whole VLM pipeline thus grows with the number of visual tokens, $K\,HW$: the
number of encoded frames $K$ (temporal) times the number of tokens per frame $HW$ (spatial).
The vision encoder computes all of them, and the language decoder processes them all in its prefill
and keeps them in its key-value (KV) cache. On a headset, the encoder's cost is critical, as it
is paid continuously for every frame. Methods that select frames or prune tokens after or inside the encoder
(\cref{sec:bg-efficient}) therefore leave this cost largely unchanged, since every sampled frame
is still encoded at full resolution. An AR headset thus needs a compression method that (i) reduces
the number of visual tokens \emph{before} the vision encoder, (ii) relies on corresponding
non-imaging signals the headset already measures, and (iii) does not modify or fine-tune the VLM.

\method{} is designed to meet these three requirements.

\begin{figure*}[t]
  \centering
  \includegraphics[width=\textwidth]{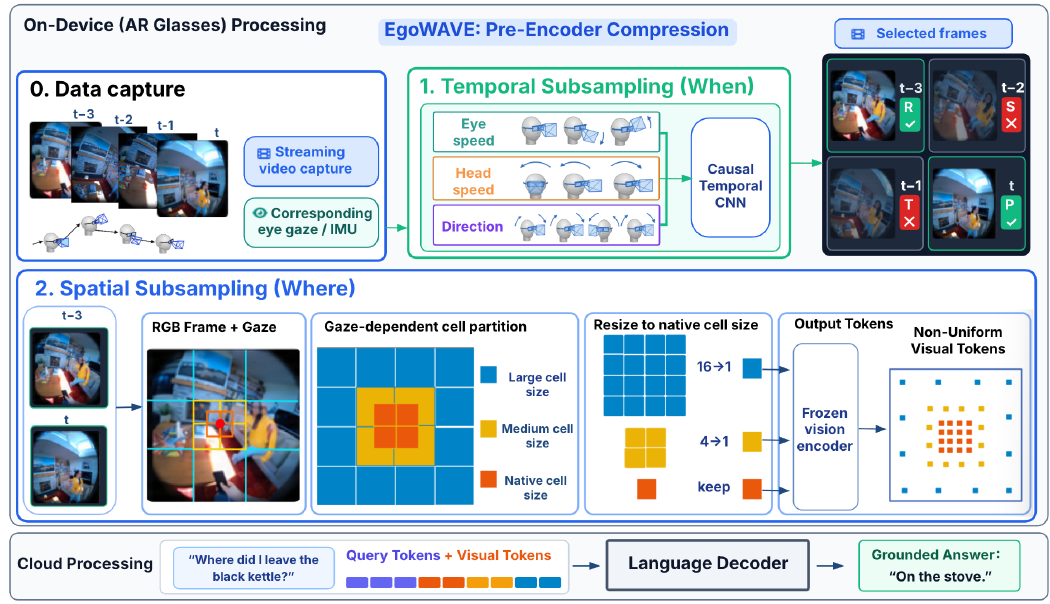}
  \caption{\textbf{Overview of \method{}.} On the AR glasses, temporal subsampling uses eye and head motion to decide \emph{when} to encode a frame, and spatial subsampling uses gaze to decide \emph{where} to spend its tokens; the frozen vision encoder then encodes only the selected, foveated frames. The language decoder runs in the cloud and answers the user's question from the resulting visual tokens.}
  \label{fig:overview}
\end{figure*}

As shown in \cref{fig:overview}, \method{} makes two decisions during video streaming. The temporal subsampling module determines \emph{when} to encode a frame. Using eye and head movements captured by the headset's eye-tracking cameras and IMU, it classifies each incoming frame into one of four gaze-scene states (\Tr{}, \Pu{}, \Rf{}, or \St{}). A send policy then decides whether to encode or discard each frame, without accessing image pixels.

The spatial subsampling module determines \emph{where} to allocate visual tokens within each selected frame. Based on the current gaze, it constructs a non-uniform patch layout that preserves the vision encoder's native patch size near the fovea while progressively enlarging patches toward the periphery. This allocates more tokens to gaze-centered regions while reducing peripheral detail. The VLM's unmodified vision encoder processes these patches, and the resulting tokens are passed to the language decoder when a question arrives. Both modules operate causally and independently of future queries, allowing tokens to be encoded during streaming and reused for subsequent questions. We describe each module next.

\subsection{Temporal Subsampling Module}
\label{sec:method-gate}

In egocentric video, how the scene changes is a function of head and eyeball movement. For instance, while the head and eyeballs are
still, consecutive frames are nearly identical; a head turn changes the view, and an eyeball
movement shifts the gaze to new content \cite{land2001eye}. Neither signal alone tells whether a
frame is worth encoding: the gaze can stay on one object while the head moves (\eg, the
vestibulo-ocular reflex during walking), or jump to new content while the head is still. The first
changes the view but not the attended content, the second the reverse, so deciding whether to
encode a frame needs both signals.
Motivated by this observation, we model how head motion and eyeball movement jointly determine the
frame-to-frame change in egocentric video, and use this relationship to decide which frames to
encode. AR headsets already measure both: eye-tracking cameras give
eyeball rotation and an IMU gives head rotation, at negligible cost compared with processing a
frame. We therefore train a lightweight network to
predict frame changes from eye and head motion alone, by self-supervised cross-modal distillation from a
frozen vision model used only during training.

\begin{figure*}[t]
  \centering
  \includegraphics[width=0.9\textwidth,trim=40 40 8 40,clip]{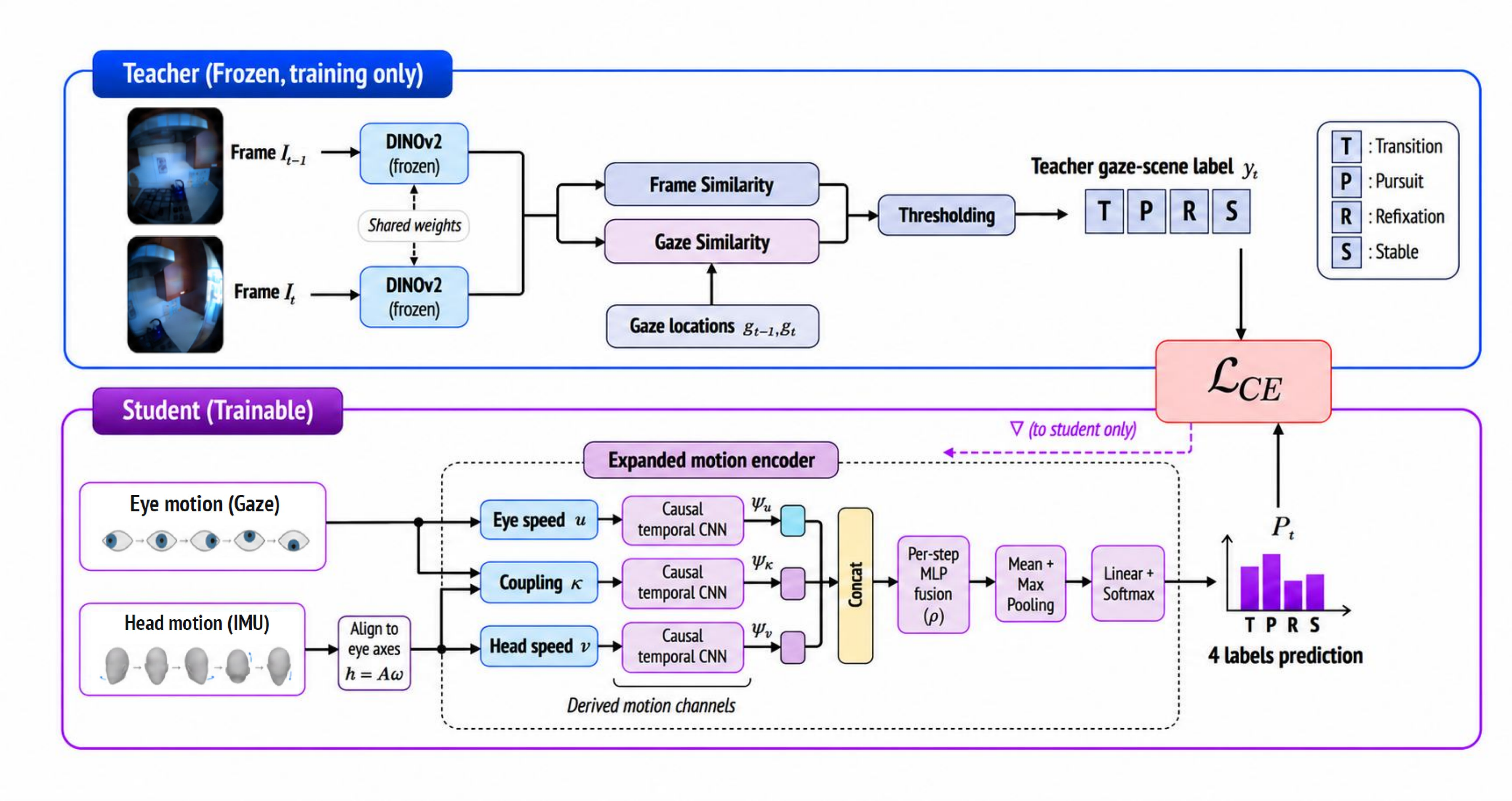}
  \caption{Training the temporal subsampling module via cross-modal distillation. Top: the frozen DINOv2 teacher compares consecutive frames using global and gaze-centered similarities to assign one of four gaze-scene states. Bottom: the student uses only head motion (IMU) and eye motion (gaze) to predict these states via cross-entropy training. Only the student runs at inference.}
  \label{fig:gate}
\end{figure*}

\noindent\textbf{Gaze-scene states.}
We characterize the change between consecutive frames $I_{t-1}$ and $I_t$ by two questions: did
the scene change, and did the content under the gaze change? Both are answered offline with a
frozen DINOv2 encoder $\phi$ \cite{oquab2024dinov2} (ViT-S/14 at 98\,px):
\begin{equation}
\small
\begin{aligned}
  s^{f}_t&=\cos\big(\phi_{\mathrm{cls}}(I_{t-1}),\,\phi_{\mathrm{cls}}(I_t)\big),\\
  s^{g}_t&=\cos\big(\phi_{\mathbf{g}_{t-1}}(I_{t-1}),\,\phi_{\mathbf{g}_t}(I_t)\big),
\end{aligned}
  \label{eq:sim}
\end{equation}
where $s^f_t$ is the \emph{frame similarity}, $s^g_t$ the \emph{gaze similarity}, $\cos$ the cosine
similarity, $\phi_{\mathrm{cls}}(I)$ the class token of frame $I$, and $\phi_{\mathbf{g}}(I)$ the
patch token of $I$ at the gaze location $\mathbf{g}$, the image point the user looks at in that
frame. Thresholding both similarities over the training videos assigns frame $t$ one of four
states $y_t$:
\begin{equation}
  \small
  y_t=\begin{cases}
    \stT~(\Tr),   & s^f_t\le\tau_f,\;\; s^g_t\le\tau_g,\\
    \stP~(\Pu),   & s^f_t\le\tau_f,\;\; s^g_t>\tau_g,\\
    \stR~(\Rf),   & s^f_t>\tau_f,\;\;   s^g_t\le\tau_g,\\
    \stS~(\St),   & s^f_t>\tau_f,\;\;   s^g_t>\tau_g.
  \end{cases}
  \label{eq:states}
\end{equation}
These are the four states from \cref{sec:intro} (\cref{fig:gate}, top). Predicting these four states,
rather than a single send-or-skip score, gives the send policy below a time series of states, from
which it decides whether to encode or discard each frame. The decision to encode or
discard a frame cannot be a per-frame label, since it also depends on the states of the preceding
frames: the first \St{} frame after a run of \Tr{} frames is worth encoding, whereas the
near-identical \St{} frames that follow are not.

\noindent\textbf{Eye-head motion signals.}
At inference, the module takes only the user's eyeball and head motion as input. Over the interval between consecutive frames $I_{t-1}$ and $I_t$,
the eye tracker provides $J$ angular velocities $\mathbf{e}_{t,j}\in\mathbb{R}^2$ of the eyeball (yaw
and pitch rates; $j=1,\dots,J$, with $J=9$), and the IMU
provides angular velocities $\boldsymbol{\omega}_{t,j}\in\mathbb{R}^3$ of the head (rotation rates
about the IMU's own three axes), which we bin and
interpolate to the same $J$ time steps as the eyeball velocities. A linear map $\mathbf{A}\in\mathbb{R}^{2\times3}$ expresses the head
rotation in the eye's yaw and pitch axes, $\mathbf{h}_{t,j}=\mathbf{A}\boldsymbol{\omega}_{t,j}$.
From these rates we form three
channels at each time step $j$:
\begin{equation}
  \small
  u_{t,j}=\|\mathbf{e}_{t,j}\|,\quad
  v_{t,j}=\|\mathbf{h}_{t,j}\|,\quad
  \kappa_{t,j}=\frac{\mathbf{e}_{t,j}^{\top}\mathbf{h}_{t,j}}{u_{t,j}\,v_{t,j}},
  \label{eq:channels}
\end{equation}
The eye
speed $u$ separates saccades from fixations, the head speed $v$ likewise separates a moving head
from a still one, and the agreement $\kappa$ between the directions of eyeball and
head movement tells whether the eyes turn with the head ($\kappa\approx+1$, a coordinated gaze
shift) or against it ($\kappa\approx-1$, the eyes counter-rotate to hold the gaze on a target).

\noindent\textbf{Gate network.}
The gate $f_\theta$ (\cref{fig:gate}, bottom), a small network with learnable parameters $\theta$, combines
these three cues to predict the state of each frame. The channels are already aligned on the same $J$
time steps (\cref{eq:channels}). We encode each channel with its own small causal temporal CNN,
$\psi_u$, $\psi_v$ and $\psi_\kappa$, to obtain per-step features $\psi_u(u_t)_j$,
$\psi_v(v_t)_j$ and $\psi_\kappa(\kappa_t)_j$, where $u_t=(u_{t,1},\dots,u_{t,J})$ and likewise
$v_t$ and $\kappa_t$. Being causal, the feature at step $j$ depends only on steps up to $j$. At
step $j$, we concatenate the three features and fuse them with an MLP $\rho$ shared across steps:
\begin{equation}
  \small
  \mathbf{z}_{t,j}=\rho\big([\psi_u(u_t)_j;\,\psi_v(v_t)_j;\,\psi_\kappa(\kappa_t)_j]\big),
  \label{eq:fuse}
\end{equation}
where $[\,\cdot\,;\cdot\,]$ denotes concatenation and $\mathbf{z}_{t,j}$ is the fused feature of
step $j$. We then pool the fused features over the window with both the mean and the maximum and
feed the result to a linear classification layer $\mathbf{W}_{\mathrm{cls}}$:
\begin{equation}
  \small
  \mathbf{P}_t=\operatorname{softmax}\big(\mathbf{W}_{\mathrm{cls}}\,
  [\operatorname{mean}_j\mathbf{z}_{t,j};\,\textstyle\max_j\mathbf{z}_{t,j}]\big),
  \label{eq:gate}
\end{equation}
where $\mathbf{P}_t\in\mathbb{R}^4$ holds the predicted probabilities of the four states,
\Tr{}, \Pu{}, \Rf{} and \St{}, with $P_{t,y}$ the probability of state $y$.

\noindent\textbf{Training.}
We train the gate by self-supervised cross-modal distillation (\cref{fig:gate}). The frozen DINOv2 encoder $\phi$
acts as the teacher: from the pixels of consecutive frames, it assigns every training window its
state $y_t$ (\cref{eq:sim,eq:states}), with no human annotation. The gate is the student: it must
predict the same state from eyeball and head motion alone, without ever seeing a pixel. The teacher
runs only offline, to produce the labels; at inference, only the student runs. We train the gate
once, independently of any VLM, by minimizing the cross-entropy between its prediction
and the teacher's state.

\noindent\textbf{Send policy.}
A causal policy turns the predicted states into send decisions $a_t\in\{0,1\}$, which encode a
frame exactly when the user has arrived at a new view or a new target:
\begin{equation}
\small
\begin{aligned}
  a_t={}&\ind[t{=}0]\;\vee\;\ind\big[\hat y_t{=}\stP\wedge\hat y_{t-1}{\neq}\stP\big]\\
        &\vee\;\ind\big[\hat y_t{\in}\{\stR,\stS\}\wedge
          (\hat y_{t-1}{\in}\{\stT,\stP\}\vee\hat y_t{=}\stR)\big],
\end{aligned}
  \label{eq:policy}
\end{equation}
The last term sends the first settled frame after every moving
stretch, i.e., the first sharp view of the scene the user has turned to, as well as every
refixation within a settled stretch, i.e., a new gaze target. The middle term sends the first frame
of every pursuit, an object the user starts to follow. Frames in the middle of a transition, which
are blurred and not yet attended \cite{matin1974saccadic}, are never sent, and neither are repeated views of the same
fixation. The set of sent frames $\mathcal{S}=\{t:a_t=1\}$ therefore follows the user's behavior
rather than a fixed rate.

\subsection{Spatial Subsampling Module}
\label{sec:method-fovea}

Human vision is foveated: fine detail is seen only near the gaze, and acuity falls steadily with
eccentricity, the angular distance from the gaze
\cite{jabbireddy2022foveated}. The periphery is still seen, but coarsely, conveying the layout and
gist of the scene rather than its details \cite{rosenholtz2016capabilities}.

Vision encoders, in contrast, treat every region alike. A ViT splits the frame into a uniform grid
of equal-sized patches and spends the same computation on each of them. On an AR
headset, which already tracks the user's gaze, such uniform tokenization is inefficient for streaming
video: the encoder spends full resolution on every frame's periphery, although the device knows
where the user is looking.

The spatial subsampling module therefore adopts a non-uniform tokenization inspired by the human
visual system: dense at the gaze and progressively coarser toward the periphery. We first describe
how we allocate patch sizes within a frame given the gaze location, then how we aggregate the
larger peripheral patches into the fixed-size input the encoder expects, and finally how we handle
their positional encodings.

\noindent\textbf{Foveal patching.}
The patch size of each region depends on how far it lies from the gaze. We measure this distance
by its \emph{eccentricity} $r$, the visual angle between the region and the gaze point under a
pinhole camera model. We use visual angle rather than pixel distance because human acuity, which we want to
mimic, is defined in visual angle.
To relate eccentricity to patch size, we borrow a standard acuity model from foveated rendering,
the cortical magnification function \cite{jabbireddy2022foveated}:
\begin{equation}
  M(r)=\frac{1}{r+a}.
  \label{eq:magnification}
\end{equation}
$M(r)$ is the sampling density the visual system devotes to eccentricity $r$, in samples per
degree. It is highest at the gaze and decays with eccentricity at a rate set by $a$: a smaller $a$
gives a sharper fall-off. Ideally, patch size would
therefore grow as $1/M(r)=r+a$, from small patches at the gaze to large ones in the periphery.
A vision encoder, however, uses token cells of a single size $c$ (\cref{sec:method}). We
therefore approximate this continuous rule with square token cells of three sizes,
$s\in\{c,2c,4c\}$. Each size is twice the next smaller one, so larger cells split evenly
into smaller ones, and cells of all three sizes tile the frame without gaps or overlaps. It
remains to choose where the token-cell size changes,
i.e., two ring radii $r_1<r_2$ around the gaze. The integral $\int_0^{r} M(r')\,dr'=\log(1+r/a)$
measures the acuity between the gaze and eccentricity $r$. We split this acuity into three equal parts, one per token-cell size. The rings therefore satisfy
$\log(1+r_i/a)=\tfrac{i}{3}\log(1+R/a)$, which gives
\begin{equation}
  r_i=a\Big[\Big(1+\frac{R}{a}\Big)^{i/3}-1\Big],\qquad i\in\{1,2\},
  \label{eq:rings}
\end{equation}
where $R$ only sets the outer end of the scale and need not lie inside the
frame. Ring $r_i$ is thus where the accumulated acuity reaches $i/3$ of its value
at $R$.
Given the rings, we build the layout $\mathcal{C}_t$: starting from the largest token cells, we
split a token cell into four smaller ones whenever its center lies inside the corresponding ring,
so token cells shrink toward the gaze. Since every token cell yields one visual
token, the token count $n_t=|\mathcal{C}_t|$ is far below that of a uniform grid. The token budget is thus set by
$(R,a)$, whose effect we study in \cref{sec:exp-ablation}.

\noindent\textbf{Patch aggregation.}
The layout contains token cells of different sizes, but a pretrained encoder accepts only
$p\times p$ patches, and its merger fuses each $m\times m$ block of patch tokens into one visual
token. To keep the VLM frozen, we leave the encoder unchanged and instead shrink every token cell to the
encoder's native $c\times c$ size: a token cell of size $s\in\{c,2c,4c\}$ is resized to $c\times c$ with
bicubic, antialiased interpolation and then cut into the encoder's usual $m\times m$ patches of side
$p$, exactly as a native token cell is. The patches of all token cells then pass together through the
encoder's unmodified patch embedding and transformer layers, and the merger fuses the $m\times m$
patches of each token cell into one visual token. A full-resolution token cell ($s=c$) is not resized at all, so its patches are exactly those the
native encoder would see. A larger token cell still produces a single token, but that token
summarizes a wider region at lower detail.

\paragraph{Positional encodings.}
Resizing changes what a patch shows, not where it lies, so each patch must be encoded at its true
location. We place each patch at the center of the
region it shows, which falls at a fractional position on the patch grid for larger token cells; 2D
rotary embeddings are computed directly at these positions, and learned position tables are sampled
there bilinearly.

\section{Experiments}
\label{sec:exp}

\begin{table}[t]
  \centering
  \footnotesize
  \setlength{\tabcolsep}{2pt}
  \caption{\textbf{Accuracy (\%) at matched token budgets.} Budget = visual tokens per question
    relative to Uniform~$K$; Uniform~$K$ uses 100\%, Blind 0\%, and all compression methods 10\%. Best result among the compression methods in bold.}
  \label{tab:main}
  \resizebox{\linewidth}{!}{%
  \begin{tabular}{@{}lccccc@{}}
    \toprule
    \textbf{Method} & \makecell{\textbf{SmolVLM2-}\\\textbf{256M}} & \makecell{\textbf{SmolVLM2-}\\\textbf{2.2B}} & \makecell{\textbf{Qwen2.5-}\\\textbf{VL-3B}} & \makecell{\textbf{Qwen3-}\\\textbf{VL-4B}} & \textbf{Avg.} \\
    \midrule
    \multicolumn{6}{@{}l}{\textbf{EgoEverything}} \\
    Uniform $K$ & 23.04 & 36.93 & 40.32 & 39.17 & 34.87 \\
    Blind (text only) & 19.59 & 32.80 & 37.17 & 36.02 & 31.40 \\
    \cmidrule(l{0pt}r{0pt}){1-6}
    Uniform $K$ + avg.\ pool & 21.41 & 34.85 & 39.11 & 37.26 & 33.16 \\
    GazeVLM~\cite{chen2025gazevlm} & 21.29 & 35.09 & 39.01 & 37.49 & 33.22 \\
    StreamingTOM~\cite{chen2026streamingtom} & 21.37 & 34.34 & \textbf{39.77} & 36.68 & 33.04 \\
    DyCoke~\cite{tao2025dycoke} & 21.20 & 35.56 & 39.55 & 36.68 & 33.25 \\
    FastVID~\cite{shen2025fastvid} & 21.92 & 34.69 & 39.05 & 37.51 & 33.29 \\
    PruneVid~\cite{huang2025prunevid} & 22.19 & 34.82 & 39.67 & 38.53 & 33.80 \\
    DTD~\cite{10.1145/3746027.3754839} & 22.26 & 35.59 & 39.13 & 37.13 & 33.53 \\
    GazeVLM-Efficient & 22.19 & 35.04 & 38.93 & 36.94 & 33.28 \\
    \textbf{\method{} (ours)} & \textbf{22.83} & \textbf{36.22} & 39.43 & \textbf{38.55} & \textbf{34.26} \\
    \midrule
    \multicolumn{6}{@{}l}{\textbf{HD-EPIC Kitchens}} \\
    Uniform $K$ & 20.85 & 37.34 & 35.66 & 49.61 & 35.87 \\
    Blind (text only) & 18.95 & 19.68 & 20.00 & 26.36 & 21.25 \\
    \cmidrule(l{0pt}r{0pt}){1-6}
    Uniform $K$ + avg.\ pool & 20.00 & 34.26 & 31.33 & 47.24 & 33.21 \\
    GazeVLM~\cite{chen2025gazevlm} & 20.13 & 37.18 & 34.56 & 48.23 & 35.03 \\
    StreamingTOM~\cite{chen2026streamingtom} & 20.21 & 37.16 & 34.89 & 48.41 & 35.17 \\
    DyCoke~\cite{tao2025dycoke} & 20.32 & 36.23 & 34.23 & 47.93 & 34.68 \\
    FastVID~\cite{shen2025fastvid} & 19.97 & 36.60 & 34.65 & 47.31 & 34.63 \\
    PruneVid~\cite{huang2025prunevid} & 20.12 & 36.06 & 34.28 & 47.96 & 34.61 \\
    DTD~\cite{10.1145/3746027.3754839} & 20.11 & 37.19 & 35.26 & 48.42 & 35.25 \\
    GazeVLM-Efficient & 19.89 & 37.08 & \textbf{35.60} & 47.41 & 35.00 \\
    \textbf{\method{} (ours)} & \textbf{20.53} & \textbf{37.23} & 35.05 & \textbf{48.49} & \textbf{35.33} \\
    \bottomrule
  \end{tabular}}
\end{table}

\subsection{Experimental Setup}
\label{sec:exp-setup}

\paragraph{Benchmarks.}
We evaluate \method{} on two egocentric Video Question-Answering (VQA) benchmarks: EgoEverything~\cite{tang2026egoeverything}
and HD-EPIC Kitchens~\cite{perrett2025hdepic}. Both are recorded with Project Aria glasses~\cite{engel2023aria}, which capture the RGB video together with gaze, eye movement and
head movement (IMU), all the signals \method{} needs.

\paragraph{Implementation.}
For both EgoEverything and HD-EPIC Kitchens, the Uniform~$K$ baseline samples $K{=}64$ frames
uniformly from each video and passes all of their visual tokens to the VLM. The compression
baselines start from these same 64 frames, so Uniform~$K$ acts as the accuracy upper bound. We
also report a Blind (text-only) baseline, in which the VLM answers from the question alone
without any visual input, as the accuracy lower bound.
We evaluate four VLMs of increasing size: SmolVLM2-256M and SmolVLM2-2.2B~\cite{marafioti2025smolvlm},
Qwen2.5-VL-3B~\cite{bai2025qwen25vl} and Qwen3-VL-4B~\cite{bai2025qwen3vltechnicalreport}. For each VLM, we compare
\method{} against eight efficient-video baselines: Uniform~$K$ with average pooling,
GazeVLM~\cite{chen2025gazevlm}, StreamingTOM~\cite{chen2026streamingtom},
DyCoke~\cite{tao2025dycoke}, FastVID~\cite{shen2025fastvid}, PruneVid~\cite{huang2025prunevid},
DTD~\cite{10.1145/3746027.3754839} and GazeVLM-Efficient. To compare accuracy at equal cost, every
baseline and \method{} is limited to 10\% of the visual tokens of Uniform~$K$, for all four
VLMs on both datasets.

\paragraph{System measurements.}
We measure system performance on two edge platforms. Qwen2.5-VL-3B, Qwen3-VL-4B and
SmolVLM2-2.2B run on an NVIDIA Jetson Orin edge GPU; as in the accuracy experiments, Uniform~$K$
samples 64 frames uniformly, and \method{} and the baselines use 10\% of its visual tokens.
SmolVLM2-256M runs on Magic Leap~2 glasses~\cite{magicleap2} in a disaggregated setup: the vision
encoder and the compression method run on the glasses' CPU, and the language decoder runs on an
NVIDIA L4 GPU in the cloud. For this setting we use a one-minute video captured with the Magic
Leap~2; Uniform~$K$ samples 10 frames, and \method{} and the baselines use 18\% of its visual
tokens.

\begin{table*}[t]
  \centering
  \scriptsize
  \setlength{\tabcolsep}{3pt}
  \caption{\textbf{System performance} per question, with 4-bit VLMs on a Jetson Orin (SmolVLM2-256M on a Magic Leap~2): compute
    (TFLOPs), time to first token as a speed-up over Uniform~$K$, and energy (J). Memory and method overhead are in the
    supplementary material. Best per column in bold.}
  \label{tab:system}
  \resizebox{\textwidth}{!}{%
  \begin{tabular}{@{}lcccccccccccc@{}}
    \toprule
    & \multicolumn{3}{c}{\textbf{Qwen2.5-VL-3B}} & \multicolumn{3}{c}{\textbf{Qwen3-VL-4B}} & \multicolumn{3}{c}{\textbf{SmolVLM2-2.2B}} & \multicolumn{3}{c}{\textbf{SmolVLM2-256M}} \\
    \cmidrule(lr){2-4}\cmidrule(lr){5-7}\cmidrule(lr){8-10}\cmidrule(lr){11-13}
    \textbf{Method} & \textbf{TFLOPs} & \textbf{TTFT} & \textbf{Energy} & \textbf{TFLOPs} & \textbf{TTFT} & \textbf{Energy} & \textbf{TFLOPs} & \textbf{TTFT} & \textbf{Energy} & \textbf{TFLOPs} & \textbf{TTFT} & \textbf{Energy} \\
    \midrule
    Uniform $K$ frames & 277.0 & 1.00$\times$ & 1053 & 348.0 & 1.00$\times$ & 1058 & 69.4 & 1.00$\times$ & 287 & 2.36 & 1.00$\times$ & 270 \\
    \cmidrule(l{0pt}r{0pt}){1-13}
    Uniform $K$ + avg.\ pool & 121.2 & 1.35$\times$ & 662 & 87.2 & 2.58$\times$ & 357 & 47.8 & 1.18$\times$ & 231 & 1.56 & 1.44$\times$ & 181 \\
    GazeVLM~\cite{chen2025gazevlm} & 104.9 & 1.36$\times$ & 629 & 63.4 & 2.98$\times$ & 291 & 47.7 & 1.21$\times$ & 226 & 2.21 & 1.01$\times$ & 300 \\
    StreamingTOM~\cite{chen2026streamingtom} & 110.4 & 1.26$\times$ & 670 & 71.2 & 2.40$\times$ & 335 & 47.6 & 0.75$\times$ & 260 & 2.23 & 0.97$\times$ & 278 \\
    DyCoke~\cite{tao2025dycoke} & 113.1 & 1.36$\times$ & 648 & 75.2 & 2.79$\times$ & 322 & 48.1 & 1.23$\times$ & 228 & 2.22 & 1.01$\times$ & 263 \\
    FastVID~\cite{shen2025fastvid} & 101.0 & 1.37$\times$ & 619 & 58.0 & 3.12$\times$ & 275 & 44.4 & 1.28$\times$ & 217 & 2.21 & 1.01$\times$ & 263 \\
    PruneVid~\cite{huang2025prunevid} & 118.4 & 1.34$\times$ & 659 & 79.8 & 2.54$\times$ & 353 & 46.8 & 1.23$\times$ & 224 & 2.21 & 1.01$\times$ & 283 \\
    DTD~\cite{10.1145/3746027.3754839} & 111.9 & 1.37$\times$ & 643 & 73.4 & 2.79$\times$ & 322 & 48.1 & 1.21$\times$ & 230 & 2.22 & 1.01$\times$ & 280 \\
    GazeVLM-Efficient & 216.6 & 0.69$\times$ & 1259 & 138.0 & 1.48$\times$ & 599 & 90.4 & 0.53$\times$ & 458 & 4.38 & 0.51$\times$ & 529 \\
    \textbf{\method{} (ours)} & \textbf{32.8} & \textbf{2.68$\times$} & \textbf{229} & \textbf{34.6} & \textbf{4.56$\times$} & \textbf{164}
      & \textbf{9.5} & \textbf{1.91$\times$} & \textbf{77} & \textbf{0.39} & \textbf{5.58$\times$} & \textbf{54} \\
    \bottomrule
  \end{tabular}}
\end{table*}

\subsection{Accuracy Performance on LVU Tasks}
\label{sec:exp-accuracy}

At 10\% of the visual tokens, \method{} stays within 0.6 points of Uniform~$K$ on both datasets and
has the best average accuracy among the compression methods, leading on three of the four VLMs
(\cref{tab:main}). It achieves this even though its temporal module never sees the image pixels,
whereas the baselines select tokens from encoded visual features.

\subsection{System Performance}
\label{sec:exp-system}

\Cref{tab:system} reports the cost per question on the edge platforms. Compared with Uniform~$K$,
\method{} reduces compute by 6.1--10.1$\times$, time to first token by 1.9--5.6$\times$ and energy
by 73--84\% across the four VLMs, and it is the most efficient method in every column. Even
compared with the most efficient baseline for each VLM, it uses 1.7--4.7$\times$ less compute,
reaches the first token 1.5--3.9$\times$ sooner and uses 40--70\% less energy.

The gap comes from the temporal subsampling module. Most baselines compress only after encoding
every sampled frame at full resolution, so they still pay the full cost of the vision encoder.
\method{} compresses \emph{before} the encoder, using non-imaging eye and head signals that are
cheap to compute. The effect is largest for SmolVLM2-256M on the Magic Leap~2, where the
vision encoder runs on the glasses' CPU. There, six of the baselines reduce compute by only 5--6\%
and leave time to first token unchanged (0.97--1.01$\times$), whereas \method{} reduces compute by
6.1$\times$ and time to first token by 5.6$\times$.

\subsection{Ablation Studies}
\label{sec:exp-ablation}
\paragraph{Effect of foveation parameters.}
On a subset of EgoEverything with Qwen3-VL-4B, we vary $R$ with $a{=}40^\circ$ fixed
(\cref{tab:fovea}, left). Accuracy rises by 2.4 points, from 40.7\% at $R{=}70^\circ$ (37.9 tokens
per frame) to 43.1\% at $R{=}180^\circ$ (95.7 tokens), and then saturates: $R{=}240^\circ$ uses
18\% more tokens (113.4) with no gain. At $R{=}70^\circ$, the high-resolution fovea is too small
to cover both the fixated object and the surrounding context needed to answer the question. Next,
we fix $R$ at $180^\circ$ or $240^\circ$ and vary $a$ (\cref{tab:fovea}, right). Raising $a$ to
$160^\circ$ or $320^\circ$ lowers accuracy by 0.5--3.4 points while using 1.6--2.1$\times$ more
tokens, because a gradual fall-off spends tokens on the periphery, which carries little of the
answer. Overall, there is an optimal setting of $(R,a)$ for the accuracy-token trade-off.

\begin{table}[t]
  \centering
  \footnotesize
  \setlength{\tabcolsep}{3pt}
  \caption{\textbf{Effect of the foveation parameters} (Qwen3-VL-4B, EgoEverything subset). Left:
    varying $R$ with $a{=}40^\circ$. Right: varying $a$ at two values of $R$; each cell gives
    accuracy (\%) and, in parentheses, tokens per frame.}
  \label{tab:fovea}
  \begin{minipage}[t]{0.36\linewidth}\centering
    \begin{tabular}{@{}ccc@{}}
      \toprule
      $R$ & Tok./frame & Acc. \\
      \midrule
      $70^\circ$  & 37.9  & 40.7 \\
      $180^\circ$ & 95.7  & \textbf{43.1} \\
      $240^\circ$ & 113.4 & \textbf{43.1} \\
      \bottomrule
    \end{tabular}
  \end{minipage}\hfill
  \begin{minipage}[t]{0.62\linewidth}\centering
    \begin{tabular}{@{}cccc@{}}
      \toprule
      $R$ & $a{=}40^\circ$ & $a{=}160^\circ$ & $a{=}320^\circ$ \\
      \midrule
      $180^\circ$ & \textbf{43.1} (96)  & 39.7 (150) & 39.7 (176) \\
      $240^\circ$ & \textbf{43.1} (113) & 42.6 (204) & 41.7 (232) \\
      \bottomrule
    \end{tabular}
  \end{minipage}
\end{table}

\section{Conclusion and Limitations}
\label{sec:conclusion}
We presented \method{}, which uses the wearer's eye and head motion to decide \emph{when} an
egocentric frame is worth encoding and the gaze to decide \emph{where} its tokens are spent, all
before the VLM's frozen vision encoder. Across four VLMs and two benchmarks, it stays within 0.6
points of Uniform~$K$ at 10\% of its budget, while reducing compute by 6.1--10.1$\times$, time to
first token by 1.9--5.6$\times$ and energy by 73--84\% on edge devices. \method{} requires a
headset with an eye tracker and an IMU, and because it never sees the pixels, it can miss scene
changes that happen without eye or head motion.

\section*{Acknowledgments}
We used Claude (Anthropic) to help draft and edit text in all sections and to format LaTeX; the
method, experiments and results are the authors' own and were verified by them.

{
    \small
    \bibliographystyle{ieeenat_fullname}
    \bibliography{main}
}

\makeatletter
\providecommand{\supptabletype}{\def\@captype{table}}
\makeatother

\clearpage
\ifdefined\arxivbuild\else\setcounter{page}{1}\fi  
\twocolumn[{%
  \centering
  {\Large\textbf{\thetitle}\\
  \vspace{0.5em}Supplementary Material\\}
  \vspace{1.0em}
  \supptabletype
  \small
  \caption{\textbf{Peak memory and method overhead} per question, with the setup of Table~2 of
    the main paper: 4-bit VLMs on a Jetson Orin (SmolVLM2-256M on a Magic Leap~2). Mem.: overall
    peak memory (GB). Ovh.: time spent in the method's own compression step (ms per question);
    Uniform~$K$ has no compression step. Best per column in bold.}
  \label{tab:supp-overhead}
  \begin{tabular*}{\textwidth}{@{\extracolsep{\fill}}lcccccccc@{}}
    \toprule
    & \multicolumn{2}{c}{\textbf{SmolVLM2-256M}} & \multicolumn{2}{c}{\textbf{SmolVLM2-2.2B}}
      & \multicolumn{2}{c}{\textbf{Qwen2.5-VL-3B}} & \multicolumn{2}{c}{\textbf{Qwen3-VL-4B}} \\
    \cmidrule(lr){2-3}\cmidrule(lr){4-5}\cmidrule(lr){6-7}\cmidrule(lr){8-9}
    \textbf{Method} & \textbf{Mem.} & \textbf{Ovh.} & \textbf{Mem.} & \textbf{Ovh.}
      & \textbf{Mem.} & \textbf{Ovh.} & \textbf{Mem.} & \textbf{Ovh.} \\
    \midrule
    Uniform $K$ & 0.708 & -- & 2.536 & -- & 4.910 & -- & 5.505 & -- \\
    \cmidrule(l{0pt}r{0pt}){1-9}
    Uniform $K$ + avg.\ pool & 0.682 & 8.25 & 2.246 & 325.17 & 3.810 & 1855.27 & 4.313 & 2930.95 \\
    GazeVLM~\cite{chen2025gazevlm} & 0.694 & 23.90 & 2.245 & 431.47 & \textbf{3.629} & 2237.24 & 4.070 & 3585.78 \\
    StreamingTOM~\cite{chen2026streamingtom} & 0.750 & 139.20 & 2.242 & 1571.51 & 3.680 & 5952.66 & 4.146 & 6631.69 \\
    DyCoke~\cite{tao2025dycoke} & 0.695 & 5.44 & 2.249 & 246.51 & 3.715 & 1393.23 & 4.190 & 2162.08 \\
    FastVID~\cite{shen2025fastvid} & 0.703 & 6.80 & 2.237 & 285.12 & 3.781 & 1760.64 & 4.477 & 2546.02 \\
    PruneVid~\cite{huang2025prunevid} & 0.697 & 10.80 & 2.232 & 294.47 & 3.790 & 1774.62 & 4.289 & 2690.04 \\
    DTD~\cite{10.1145/3746027.3754839} & 0.690 & 7.53 & 2.249 & 252.88 & 3.700 & 1430.52 & 4.170 & 2173.68 \\
    GazeVLM-Efficient & 0.731 & 30.46 & 2.263 & 445.17 & 3.882 & 3165.85 & 4.707 & 4476.55 \\
    \textbf{\method{} (ours)} & \textbf{0.634} & \textbf{1.72} & \textbf{2.217} & \textbf{196.43}
      & 3.671 & \textbf{663.80} & \textbf{3.829} & \textbf{898.45} \\
    \bottomrule
  \end{tabular*}
  \vspace{1.5em}
}]
\appendix

\section{Memory and Method Overhead}
\label{sec:supp-overhead}

Table~2 of the main paper reports end-to-end compute, time to first token and energy.
\Cref{tab:supp-overhead} complements it with peak memory and the time each method spends per
question on its own compression step, on the same hardware and VLMs.

\paragraph{Memory.}
\method{} lowers peak memory relative to Uniform~$K$ by 10--30\% (25\%, 30\%, 13\% and 10\% on
Qwen2.5-VL-3B, Qwen3-VL-4B, SmolVLM2-2.2B and SmolVLM2-256M), and it uses the least memory on three
of the four VLMs; on Qwen2.5-VL-3B, GazeVLM~\cite{chen2025gazevlm} is 0.04\,GB lower. The baselines
still encode every sampled frame at full resolution, so their savings come mainly from the
decoder. This shows most clearly on SmolVLM2-256M, where the vision encoder runs on the glasses:
the baselines save at most 3.7\%, and StreamingTOM~\cite{chen2026streamingtom} and
GazeVLM-Efficient even use more memory than Uniform~$K$, while \method{} saves 10.4\%.

\begin{table}[t]
  \centering
  \footnotesize
  \setlength{\tabcolsep}{2pt}
  \caption{\textbf{Contribution of each module} (accuracy, \%) on the 25 Aria Everyday Activities
    (AEA) videos of EgoEverything (2,312 questions). All rows except Uniform~$K$ encode the same number of frames.
    T: frames chosen by the temporal module instead of evenly spaced. S: each frame foveated around
    the gaze. Best in bold.}
  \label{tab:supp-ablation}
  \resizebox{\linewidth}{!}{%
  \begin{tabular}{@{}lccccccc@{}}
    \toprule
    \textbf{Method} & \textbf{T} & \textbf{S} & \makecell{\textbf{SmolVLM2-}\\\textbf{256M}} &
      \makecell{\textbf{SmolVLM2-}\\\textbf{2.2B}} & \makecell{\textbf{Qwen2.5-}\\\textbf{VL-3B}} &
      \makecell{\textbf{Qwen3-}\\\textbf{VL-4B}} & \textbf{Avg.} \\
    \midrule
    Uniform $K$ (all frames) &  &  & 23.57 & 38.37 & 42.04 & 42.00 & 36.50 \\
    \cmidrule(l{0pt}r{0pt}){1-8}
    Uniform, budget frames & -- & -- & 22.71 & 37.93 & 41.57 & 41.35 & 35.89 \\
    Temporal only & \checkmark & -- & 23.53 & 38.12 & 42.26 & 41.96 & 36.47 \\
    Spatial only & -- & \checkmark & 23.24 & 38.10 & 41.97 & 41.53 & 36.21 \\
    \textbf{\method{}} & \checkmark & \checkmark & \textbf{23.87} & \textbf{39.20} & \textbf{43.12}
      & \textbf{42.80} & \textbf{37.25} \\
    \bottomrule
  \end{tabular}}
\end{table}

\paragraph{Overhead.}
\method{}'s compression step is also the cheapest on all four VLMs, 1.3--3.2$\times$ faster than
the cheapest baseline (DyCoke~\cite{tao2025dycoke}), because its decisions come from a
4.4k-parameter network over eye and head motion and from the gaze position, rather than from
visual features. StreamingTOM and the two gaze-based baselines are the most costly. Lower memory
and lower overhead together show that the savings in Table~2 of the main paper are not offset by
the cost of \method{}'s own decisions.

\section{Contribution of Each Module}
\label{sec:supp-ablation}

\Cref{tab:supp-ablation} separates the two modules on the 25 Aria Everyday Activities (AEA)
videos of EgoEverything~\cite{tang2026egoeverything} (2,312 questions). This setting uses a larger
frame budget than Table~1 of the main paper, so absolute numbers differ. All variants except Uniform~$K$
encode the same number of frames, so differences come only from \emph{which} frames are encoded
and \emph{how}. Choosing frames with the temporal module instead of spacing them evenly improves
accuracy on all four VLMs ($+0.58$ points on average) and recovers the accuracy of Uniform~$K$
(36.47 vs.\ 36.50) with fewer frames. Foveating the evenly spaced frames reduces the tokens per
frame without losing accuracy ($+0.32$ points on average), suggesting that full-resolution
periphery contributes little to the answers. Combining both modules gives the best result on every
VLM, $+1.36$ points over uniform sampling at the same budget, which is more than the sum of the two
individual gains ($+0.90$). The modules are therefore complementary: the temporal module selects
informative moments, and the spatial module spends their tokens where the wearer looks. At this
budget, \method{} even exceeds Uniform~$K$ by 0.75 points on average, indicating that the
redundant frames and peripheral detail it removes carry little useful information and can distract
the VLM.

\section{Which Signals Does the Temporal Gate Need?}
\label{sec:supp-gate-signals}

\Cref{tab:supp-gate} removes each input stream of the temporal gate in turn. Labels come from
frozen DINOv2 on Aria Everyday Activities videos, as in Sec.~3 of the main paper; the gate never
sees pixels. Every variant is trained on the same rows with 5-fold cross-validation split by video,
and scored once on a locked test set of 12 videos (2,285 frame pairs) by the 5-fold ensemble.

The two signals are complementary. Head motion from the IMU mainly reveals whether the view
changes, so IMU only outperforms eye only on \Pu{} ($+7.2$) and \Tr{} ($+3.5$), while eye motion
reveals whether the attended content changes, so eye only is better on \Rf{} ($+3.5$). Gaze alone
is the weakest variant (76.7 mean AUC). Combining both raises the mean to 82.0 ($+5.3$ over eye only
and $+2.7$ over IMU only), with the largest gains on the two states defined by both signals,
\Pu{} and \Rf{}. Adding the agreement between eye and head directions improves every state, most on
\Pu{} and \Rf{}, reaching 82.5 mean AUC. \Tr{} and \St{}, where both signals agree, are the easiest
(about 90); \Rf{}, where the gaze shifts within a still view, remains the hardest (71.2).

\begin{table}[t]
  \centering
  \footnotesize
  \setlength{\tabcolsep}{3pt}
  \caption{\textbf{Input signals of the temporal gate:} one-vs-rest AUC (\%) per gaze--scene state
    on the locked test set (12 Aria Everyday Activities videos, 2,285 frame pairs). Eye: eye-in-head
    speed. IMU: head speed. Full: eye + IMU + agreement between their directions. Best in bold.}
  \label{tab:supp-gate}
  \resizebox{\linewidth}{!}{%
  \begin{tabular}{@{}lccccc@{}}
    \toprule
    \textbf{Signals} & \textbf{\Tr{}} & \textbf{\Pu{}} & \textbf{\Rf{}} & \textbf{\St{}} & \textbf{Mean} \\
    \midrule
    Eye only & 85.1 & 67.8 & 67.2 & 86.6 & 76.7 \\
    IMU only & 88.6 & 75.0 & 63.7 & 89.7 & 79.3 \\
    Eye + IMU & 88.9 & 78.3 & 70.5 & 90.2 & 82.0 \\
    \textbf{Full (ours)} & \textbf{89.2} & \textbf{79.1} & \textbf{71.2} & \textbf{90.4} & \textbf{82.5} \\
    \bottomrule
  \end{tabular}}
\end{table}

\section{On-Device Implementation on Magic Leap 2}
\label{sec:supp-device}

\begin{figure}[t]
  \centering
  \includegraphics[width=0.85\linewidth]{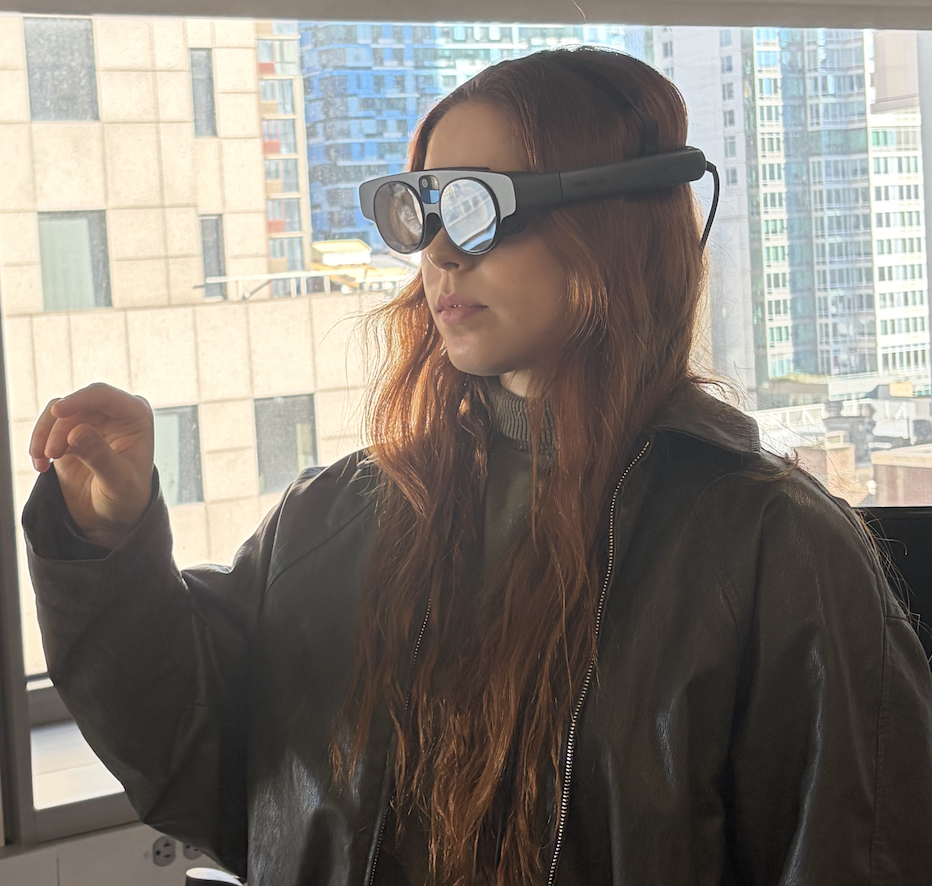}
  \caption{\textbf{\method{} running on a Magic Leap~2 headset.} The headset's eye tracker and IMU
    drive the temporal and spatial modules, and the vision encoder runs on the headset, while the
    language decoder runs in the cloud.}
  \label{fig:supp-device}
\end{figure}

We implemented \method{} on a Magic Leap~2 headset (\cref{fig:supp-device}) in the disaggregated
setup of Sec.~4.1 of the main paper. The temporal and spatial modules run on the headset, driven by
its own eye tracker and IMU, together with the vision encoder of SmolVLM2-256M on the headset's
CPU. Only the resulting visual tokens are sent to the language decoder on an NVIDIA L4 GPU in the
cloud. On this device, \method{} reduces time to first token by 5.6$\times$ and energy by 80\%
relative to Uniform~$K$ (Table~2 of the main paper), with a compression overhead of only 1.72\,ms
per question (\cref{tab:supp-overhead}).

\section{Qualitative Examples of Foveated Tokenization}
\label{sec:supp-fovea-qual}

\begin{figure*}[p]
  \centering
  \includegraphics[width=0.82\textwidth]{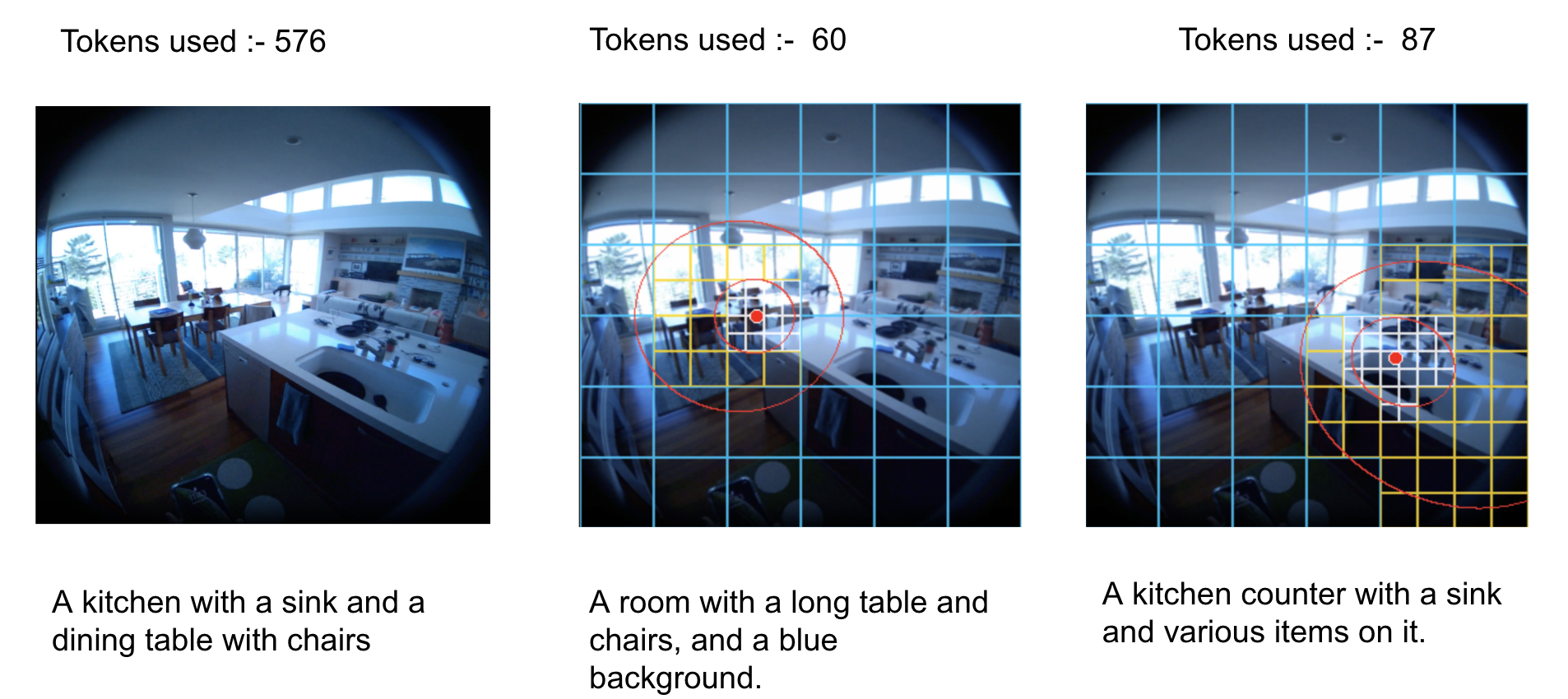}\\[4pt]
  \includegraphics[width=0.82\textwidth]{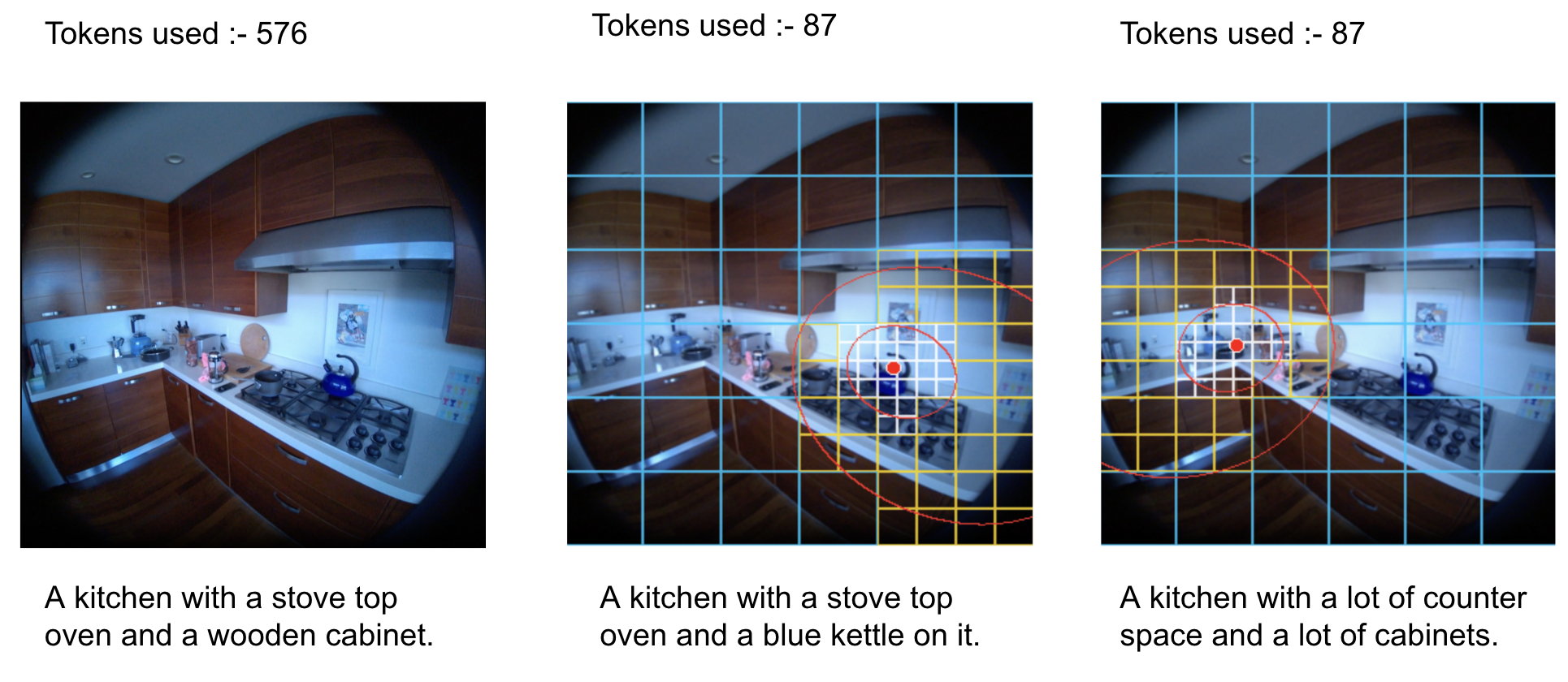}\\[4pt]
  \includegraphics[width=0.82\textwidth]{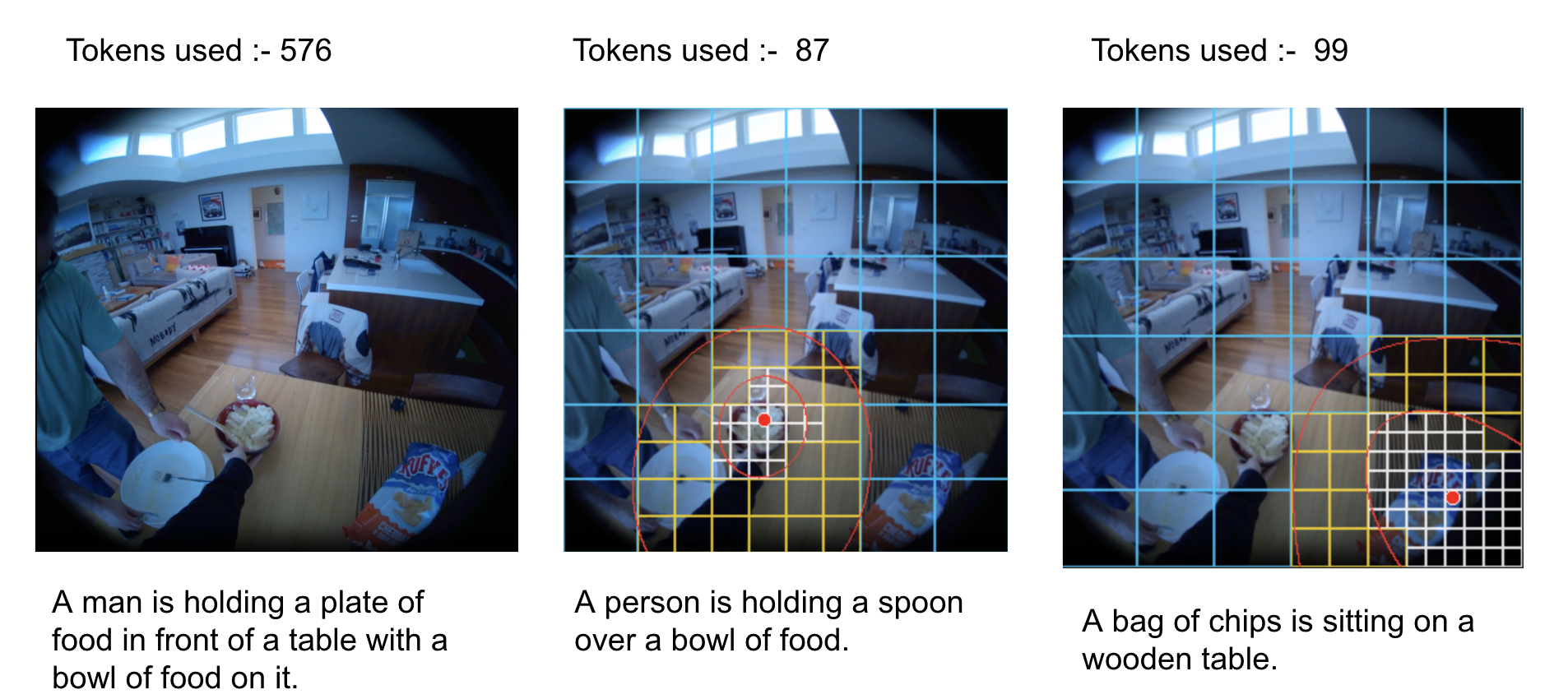}
  \caption{\textbf{Gaze-dependent descriptions with foveated tokens} (LLaVA-1.5-7B, prompt
    ``Describe this image in one sentence.''). Left: the full-resolution frame (576 tokens). Middle
    and right: the same frame foveated around two gaze points chosen by hand (red dot; white,
    yellow and blue cells are fine, medium and coarse; red circles are the ring radii). With
    10--17\% of the tokens, each description focuses on the gazed object, while the coarse
    periphery is summarized only vaguely.}
  \label{fig:supp-fovea-qual}
\end{figure*}

\Cref{fig:supp-fovea-qual} illustrates the spatial module on three frames from Aria Everyday
Activities~\cite{lv2024aea}. To show that the foveation is not tied to one encoder, we apply it
without training to LLaVA-1.5-7B, whose CLIP ViT-L/14 encoder produces 576 tokens per image, with
patches of 14, 28 and 56\,px from the fovea outward, and prompt it to describe each frame. With
60--99 tokens (10--17\% of the full input), the descriptions follow the gazed region: the same
frame is described as a stove with a blue kettle or as a counter with cabinets, and as a bowl of
food or a bag of chips, depending on where the gaze falls. Away from the gaze, the coarse periphery
yields only a vague summary of the scene (\eg, ``a blue background''), as intended: detail is kept
where the wearer looks.

\end{document}